\documentclass{article}

\usepackage[dblblindworkshop,final]{neurips_2026}
\workshoptitle{Interpreting Agent Behavior}

\usepackage[utf8]{inputenc}
\usepackage[T1]{fontenc}
\usepackage{amsmath}
\usepackage{amsfonts}
\usepackage{booktabs}
\usepackage{array}
\usepackage{tabularx}
\usepackage{multirow}
\usepackage{graphicx}
\usepackage{fvextra}
\usepackage{microtype}
\usepackage[table]{xcolor}
\usepackage{url}
\usepackage{hyperref}

\definecolor{prismgold}{RGB}{184,134,11}
\definecolor{prismviolet}{RGB}{118,75,162}

\newcommand{\paperfigure}[1]{%
  \IfFileExists{#1}{%
    \includegraphics[width=\linewidth]{#1}%
  }{%
    \fbox{\parbox[c][1in][c]{0.9\linewidth}{\centering
      Figure file not included in upload.\\
      \texttt{\detokenize{#1}}}}%
  }%
}

\newcommand{\analysisfigure}[2]{%
  \IfFileExists{#1}{%
    \includegraphics[width=\linewidth]{#1}%
  }{%
    \fbox{\parbox[c][0.65in][c]{0.94\linewidth}{\centering
      \textbf{Figure pending}\\#2}}%
  }%
}

\title{Generalist Terminal-Use Agents for Event Extraction in Aviation Accident Investigations}

\author{
  Jaya Adithya Pavuluri\thanks{Corresponding author: \texttt{jpavulu2@asu.edu}}
  \quad Ming Shen \quad Ben Zhou \\
  Arizona State University
}

\begin{document}
\maketitle
\begin{abstract}
Generalist terminal-use agents can operate over heterogeneous aviation investigation evidence, but converting that evidence into standardized safety codes remains difficult. We evaluate two model backbones across three harnesses on 134 NTSB cases, requiring agents to produce occurrence-code and phase-of-flight-code pairs from raw evidence without a fixed preprocessing pipeline. The strongest system reaches 40.54\% tuple micro-F1. The gold-narrative ablation shows that substantial taxonomy-coding difficulty remains even when evidence extraction is simplified. Behavioral profiling reveals substantial variation in how agents explore and process the same investigation evidence, but these differences are difficult to interpret in terms of coding performance and do not consistently correspond to higher scores. These findings present aviation accident records as a realistic testbed for studying agents on complex, safety-critical tasks.
\end{abstract}

\section{Introduction}

Each year, aviation safety organizations process large numbers of civil aviation accidents, producing detailed records that require sustained expert analysis. These investigations are intended not to assign blame or liability, but to convert case-specific evidence into reusable safety knowledge for accident prevention: identifying what happened, when it happened, what causal or contributing factors were involved, and how similar events can be avoided \citep{icao_annex13,ntsb_investigation_manual}. Because these lessons are most useful when compared across many cases and reporting organizations, international bodies such as ICAO and national investigation agencies have developed standardized taxonomies that encode accident and incident information using fixed categories with fine-grained, domain-specific boundaries \citep{icao_adrep_taxonomy,ntsb_aviation_coding_manual}. Although the target labels can be framed as a classification problem, the input is not straightforward.

Aviation investigations are socio-technical and can generate substantial volumes of multimodal evidence, with relevant information, file formats, and degrees of noise varying across cases. This volume and variability makes fixed preprocessing and retrieval systems costly to design and scale across large, heterogeneous dockets \citep{wang2024mineruopensourcesolutionprecise, zhang2026documentparsingunveiledtechniques}. Agents equipped with a general computation substrate such as Python offer a potential alternative: they can inspect available materials, decide what evidence to extract, and construct extraction strategies on demand rather than rely on a fixed preprocessing pipeline \citep{wang2024executablecodeactionselicit}.

This raises our central question: can current generalist terminal-use agents turn messy accident evidence into standardized codes by iteratively inspecting files, executing extraction tools, and using the results to decide what to examine next, without a fixed preprocessing pipeline? We evaluate this question on one aspect of aviation accident coding: reconstructing the sequence of aircraft events. We assemble a dataset of 134 NTSB cases from the last decade, stratified across major CICTT category groups. For each case, an agent is placed in a sandbox containing the case evidence and taxonomy instructions, and must output the sequence of events for the aircraft involved in the accident as occurrence-code and phase-of-flight-code pairs. We evaluate outputs against investigator-annotated gold sequences using multiple F1 metrics.

Our results show that fine-grained event extraction remains challenging for current generalist terminal-use agents. Behavioral profiling reveals substantial differences in how models and harnesses explore and process evidence from the same cases. These differences do not consistently correspond to coding performance, making it difficult to identify which behaviors support more accurate predictions. The gold-narrative ablation also shows that substantial classification difficulty remains even when evidence extraction is simplified.

Our contributions are threefold:
\begin{itemize}
    \item \textbf{Task and retrieval setup.} We identify and formulate an aviation-safety evaluation setting in which a terminal-use agent explores a collection of investigation files to retrieve and interpret evidence, rather than relying on a fixed retrieval pipeline.
    \item \textbf{Empirical evaluation.} We evaluate current terminal-use agents on 134 NTSB cases to assess how well they convert raw investigation evidence into standardized safety codes.
    \item \textbf{Behavioral profiling.} We characterize substantial variation in how models and harnesses explore and process the same investigation evidence, and highlight the difficulty of interpreting these behaviors in relation to coding performance.
\end{itemize}

\section{Related work}
Direct analysis of raw aviation accident investigation evidence remains largely absent from NLP. Prior aviation-safety NLP work is adjacent: it focuses on textual narratives and conventional supervised methods \citep{TANGUY201680,ZHANG2021105390}.

Our work extends generalist-agent evaluation to safety-critical evidence analysis. Existing benchmarks study agents across tool use, software engineering, web interaction, and multimodal tasks \citep{liu2025agentbenchevaluatingllmsagents,mialon2023gaiabenchmarkgeneralai,jimenez2024swebenchlanguagemodelsresolve,xie2024osworldbenchmarkingmultimodalagents,zhou2024webarenarealisticwebenvironment}. Within this broader landscape, CodeAct motivates general-purpose computation as an agent action space \citep{wang2024executablecodeactionselicit}, while Terminal-Bench and LongCLI-Bench evaluate agents on realistic terminal-based and long-horizon technical work \citep{merrill2026terminalbenchbenchmarkingagentshard,feng2026longclibenchpreliminarybenchmarkstudy}.

Terminal agents also support professional work beyond programming: StarShell studies enterprise automation, and TUA-Bench spans everyday, scientific, and engineering workflows \citep{bechard2026terminalagentssufficeenterprise,chen2026tuabench}. Our setting complements this work by requiring agents to interpret heterogeneous evidence from real accident investigations and map it to expert-annotated safety taxonomy codes. The distinguishing challenge is the combination of evidence exploration and domain-specific coding in a safety-critical setting.

\begin{figure}[b]
  \centering
  \paperfigure{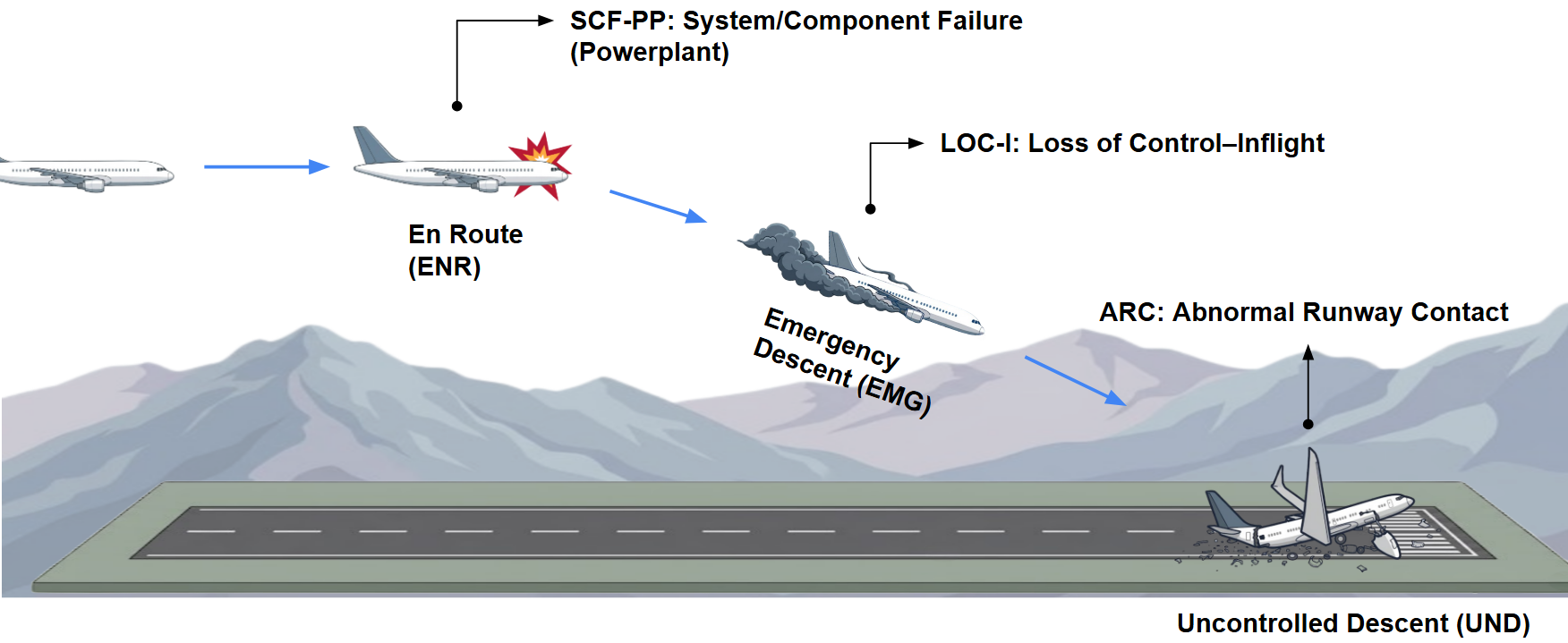}
  \caption{Example coded aircraft sequence of events.}
  \label{fig:event-sequence}
\end{figure}

\section{Dataset}
We use National Transportation Safety Board (NTSB) accident dockets because they provide a rare public source that connects real investigation materials with standardized aviation safety codes. The NTSB investigates U.S. civil aviation accidents and, for investigated cases, releases case records that include both the evidence files assembled by investigators and a final report summarizing their findings \citep{ntsb_investigative_process,fielding2011ntsb_systemic_risk}.

The target codes are stored in an accessible database and annotated using a consistent aviation safety taxonomy. The annotations include internal NTSB categories as well as corresponding CICTT categories. We use the CICTT taxonomy because it is coarser, well-defined, and suitable for our evaluation. It defines 36 standardized occurrence categories, such as abnormal runway contact (ARC) and controlled flight into terrain (CFIT). In our task, each event is represented as an occurrence category paired with one of 13 broad phase-of-flight categories, such as takeoff (TOF) and landing (LDG), indicating when that occurrence happened during the aircraft’s history of flight \citep{icao_adrep_taxonomy}. Figure~\ref{fig:event-sequence} illustrates an example aircraft event sequence with occurrence and phase-of-flight codes.

Event coding requires reconstructing what happened, not simply finding label names in a report. A single accident can involve several events, so one category may not capture the sequence \citep{icao_adrep_taxonomy}. The evidence for each event may be spread across sentences and files without explicitly naming the relevant category. Coders must therefore connect those details and distinguish between closely related taxonomy values---a challenge even for human experts.

Our dataset contains 134 cases over the last decade sampled across major CICTT category groups to cover diverse accident types. The largest docket contains 47 files, and dockets contain 9.6 files on average. Some NTSB cases contain hundreds of files, especially major Class 1 commercial aviation investigations, which are outside the scope of this study. Even within this limit, the evidence may include documents, tables, images, video, audio, geospatial files, and archives, making the dataset a realistic testbed for evaluating whether agents can construct extraction strategies over heterogeneous accident evidence.

\section{Agent setup}

\begin{figure}[b]
  \centering
  \paperfigure{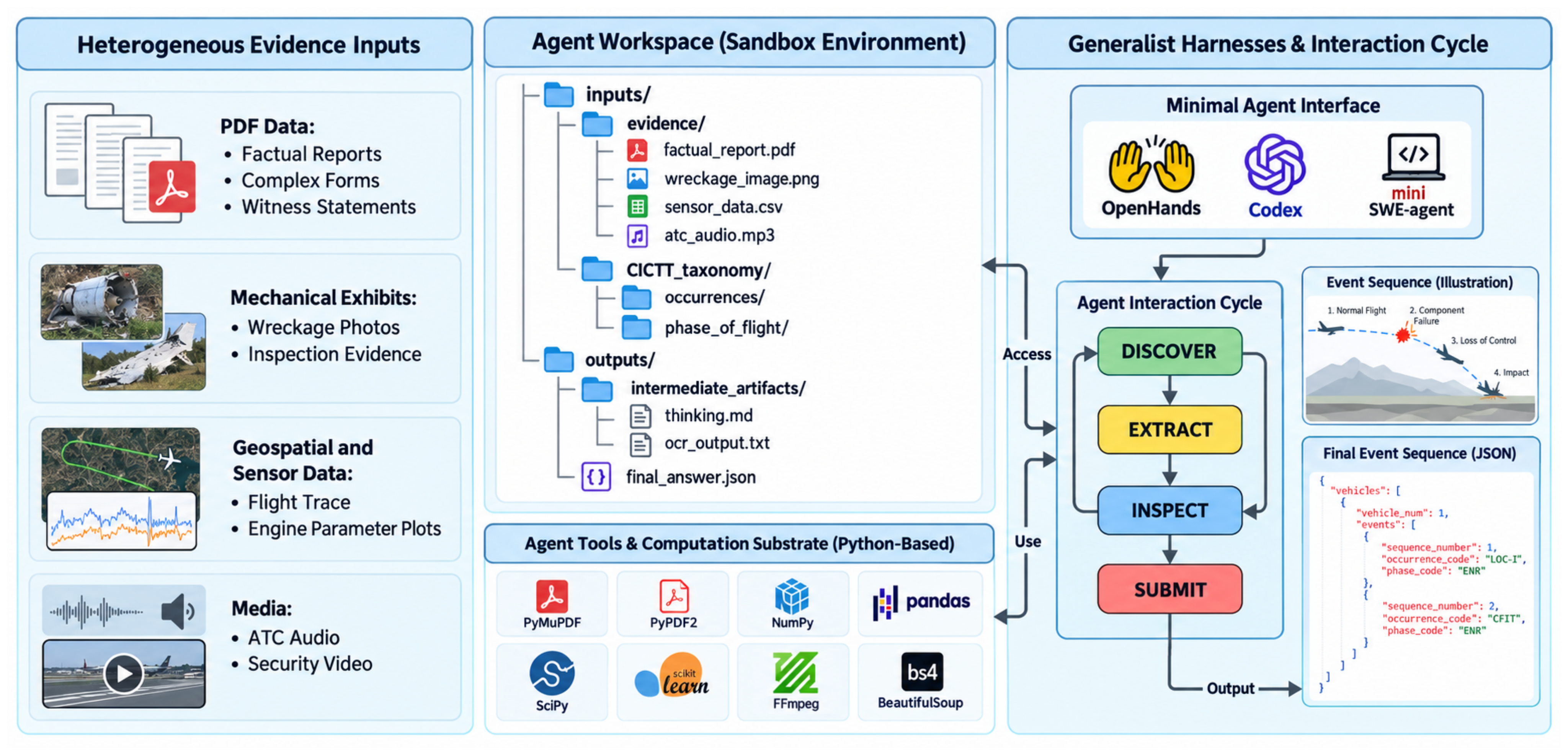}
  \caption{Agent environment and typical evidence formats.}
  \label{fig:agent-environment}
\end{figure}

Our setup is designed to evaluate the general capabilities of these models rather than those of an engineered aviation-specific system. We therefore minimize task-specific orchestration and provide general-purpose computation and file-interaction tools, leaving agents to decide which evidence to inspect and how to extract relevant information. Specialized retrieval pipelines or domain-specific tools could improve performance, but would shift part of the evaluated capability from the model to the surrounding system design. A flexible execution environment is also necessary because accident dockets have no single reliable input representation. Even within a single format such as PDF, files may combine extractable text, scanned pages, forms, tables, and embedded images; other evidence formats introduce additional processing requirements. This variability can make fixed extraction procedures cumbersome to design and adapt across cases.

\paragraph{Evaluation infrastructure.} Harbor coordinates trials in isolated containers \citep{Harbor_Framework} and provides a common environment for agent scaffolds, including OpenHands \citep{wang2026openhandssoftwareagentsdk}, Codex CLI (Codex) \citep{openai2025codexcli}, and Mini-SWE-Agent (Mini-SWE in tables) \citep{yang2024sweagent}. Each trial gives the agent access only to the case's evidence and the CICTT taxonomy definitions, stored separately; gold labels remain hidden.

\paragraph{Agent capabilities.} Each scaffold exposes terminal-based command and code execution, file inspection and editing, image viewing, and iterative reasoning, allowing the agent to adapt its extraction strategy to the available evidence. The environment includes Python libraries and system utilities for processing heterogeneous files. The agent cannot directly open these binary files; it must first convert them into an inspectable representation, for example by extracting or OCRing text, rendering document pages as images, or using format-specific utilities. Agents can also store intermediate artifacts and observations to support iterative analysis.

\paragraph{Prediction task.} The agent is instructed to analyze the evidence and reconstruct the sequence of events for the aircraft involved in the accident and save its prediction as a structured JSON file. Each predicted event must include both the occurrence-category code and the phase-of-flight code.

\section{Evaluation}
\paragraph{Evaluation scope.} We evaluate predicted event sequences against investigator-annotated codes. Although the annotation order reflects the chronological development of the accident, the coding scheme does not impose global ordering constraints between events. We therefore do not evaluate full ordered-sequence reconstruction or treat the sequence as a causal graph. Instead, our evaluation focuses on whether models recover the expert-selected event codes from raw accident evidence.

\paragraph{Metrics.} We report three F1 metrics. Occurrence-code F1 measures recovery of the correct occurrence categories, regardless of phase of flight. Phase-code F1 measures recovery of the correct phase-of-flight categories, regardless of occurrence category. Event-tuple F1 is stricter: a predicted event is correct only when both its occurrence code and phase code match a gold event. Because occurrence categories are not mutually exclusive, models are expected to recover every pertinent coded event rather than only a primary event. These metrics measure agreement with expert annotations rather than absolute ground truth.

\paragraph{Bootstrap uncertainty and model comparisons.}
Because the evaluation uses a finite sample, point estimates and model gaps may reflect sampling variation rather than stable performance differences. We therefore use case-level bootstrap resampling over the 134 cases, reporting 95\% confidence intervals from 10,000 replicates \citep{koehn-2004-statistical,bestgen-2022-please}.

\section{Results}
Fine-grained aviation event coding remains difficult: the strongest raw-evidence system reaches only 40.54\% event-tuple micro-F1 (Table~\ref{tab:scores}). Two patterns stand out: harness point-estimate rankings differ between the two models, and individual codes score higher than complete event pairs.

\paragraph{Harness point-estimate rankings differ between the two models.}
GPT-5.6-Sol achieves higher point estimates than Gemma-4-31B on every reported metric within each harness, but no harness has the highest point estimates for both models. For GPT-5.6-Sol, tuple micro-F1 is nearly identical under Mini-SWE-Agent (40.54\%) and Codex (40.49\%), with OpenHands slightly lower (39.02\%). For Gemma-4-31B, OpenHands leads (34.46\%), followed by Mini-SWE-Agent (32.83\%) and Codex (28.90\%). Thus, based on point estimates, the model ranking is stable across harnesses, while the harness ranking changes across models, with a wider spread for Gemma-4-31B.

\paragraph{Individual codes score higher than complete pairs.}
Every baseline configuration achieves higher occurrence-code and phase-code micro-F1 than event-tuple micro-F1. For GPT-5.6-Sol with Mini-SWE-Agent, the scores are 52.43\% for occurrences and 56.22\% for phases, but only 40.54\% for occurrence--phase pairs. The challenge is not just identifying what happened or when it happened, but getting both right for the same event.

\paragraph{Gold-narrative ablation.}
To reduce the evidence-extraction burden, we provide gold investigator narratives and factual summaries from each case's public-facing NTSB final report and request event sequences in the same output format. Tuple micro-F1 rises to 48.43\% for GPT-5.6-Sol and 44.90\% for Gemma-4-31B, exceeding their respective best raw-evidence baselines by 7.89 and 10.44 percentage points. Both models also achieve higher point estimates on every other reported metric relative to their strongest baseline for that metric. These gains suggest that access to consolidated investigator accounts helps, but tuple micro-F1 remains below 50\% for both models. The remaining gap suggests that mapping the supplied information to the expert-selected occurrence and phase codes remains difficult even when raw-evidence processing is simplified.

\begin{table}[tbp]
  \caption{Model performance across agent harnesses and gold-narrative ablations. Bold marks the highest raw-evidence tuple micro-F1. Gold-colored labels marked with $\dagger$ denote input ablations. All F1 scores are reported as percentages. Subscripted $\pm$ values indicate half-widths of 95\% confidence intervals over cases.}
  \label{tab:scores}
  \centering
  \setlength{\tabcolsep}{6pt}

  \begin{tabular*}{\linewidth}{@{\extracolsep{\fill}}llcccc@{}}
    \toprule
    \multirow{2}{*}{Model} & \multirow{2}{*}{Harness / ablation} & Tuple & \multicolumn{2}{c}{Occurrence} & Phase \\
    & & Micro-F1 & Micro-F1 & Macro-F1 & Micro-F1 \\
    \midrule
    \multirow{4}{*}{GPT-5.6-Sol} & OpenHands & $39.02_{\pm 5.15}$ & $50.22_{\pm 4.40}$ & $49.87_{\pm 4.68}$ & $53.37_{\pm 5.40}$ \\
     & Codex & $40.49_{\pm 4.99}$ & $51.71_{\pm 4.82}$ & $51.14_{\pm 5.12}$ & $57.18_{\pm 4.66}$ \\
     & Mini-SWE & $\mathbf{40.54}_{\pm 4.92}$ & $52.43_{\pm 4.82}$ & $53.26_{\pm 5.02}$ & $56.22_{\pm 4.95}$ \\
     & \textcolor{prismgold}{Gold narrative\textsuperscript{\(\dagger\)}} & $48.43_{\pm 4.77}$ & $57.55_{\pm 4.37}$ & $56.70_{\pm 5.01}$ & $63.52_{\pm 4.65}$ \\
    \midrule
    \multirow{4}{*}{Gemma-4-31B} & OpenHands & $34.46_{\pm 4.93}$ & $43.48_{\pm 4.65}$ & $43.68_{\pm 5.12}$ & $52.50_{\pm 4.96}$ \\
     & Codex & $28.90_{\pm 4.83}$ & $41.86_{\pm 4.69}$ & $40.24_{\pm 5.31}$ & $49.50_{\pm 5.43}$ \\
     & Mini-SWE & $32.83_{\pm 4.83}$ & $41.21_{\pm 4.61}$ & $39.81_{\pm 4.80}$ & $53.60_{\pm 5.24}$ \\
     & \textcolor{prismgold}{Gold narrative\textsuperscript{\(\dagger\)}} & $44.90_{\pm 4.69}$ & $57.48_{\pm 4.35}$ & $57.81_{\pm 5.09}$ & $61.90_{\pm 4.33}$ \\
    \bottomrule
  \end{tabular*}

\end{table}

\section{Behavioral Analysis}

Different model--harness pairings may take different paths from evidence to codes, yet achieve similar or different F1 scores. Task-level F1 captures the outcome, but not what agents do along the way. To examine this process, we analyze 21,705 actions across 804 trajectories, covering two model backbones, three agent scaffolds, and 134 accident dockets. Using an LLM-as-a-judge to annotate each action, we characterize how agents allocate and sequence their work, which evidence modalities they use, and where execution errors occur. We then examine how these behavioral patterns and processing effort relate to final coding performance.

\subsection{Trajectory Annotation}

Because agents interact with evidence primarily through general-purpose code execution, tool names and commands alone do not reliably indicate what an action is doing. Agents may dynamically compose several operations within generated commands or scripts, so the same shell interface can be used for different purposes depending on the surrounding trajectory. We therefore annotate actions by their functional role rather than their raw tool name.

We treat each tool invocation as one \emph{action}. We manually specify the action labels shown in Table~\ref{tab:action_labels} as a task-informed abstraction of the evidence-to-code workflow. An LLM-as-a-judge then assigns each action the appropriate label and, where applicable, an evidence modality based on the invocation, its resulting observation, and local trajectory context provided through a sliding window.

\begin{table}[t]
  \caption{Action labels used for trajectory analysis.}
  \label{tab:action_labels}
  \centering
  \small
  \setlength{\tabcolsep}{8pt}
  \renewcommand{\arraystretch}{1.2}
  \setlength{\extrarowheight}{3pt}
  \rowcolors{2}{gray!7}{white}
  \begin{tabularx}{\linewidth}{>{\raggedright\arraybackslash}p{0.18\linewidth}>{\raggedright\arraybackslash}X}
    \toprule
    \rowcolor{gray!16}
    \textbf{Action} & \textbf{Definition and examples} \\
    \midrule
    \textbf{Discover} & Enumerate available files or inspect file metadata without reading substantive content (e.g., \texttt{ls}, \texttt{find}, \texttt{file}, \texttt{pdfinfo}). \\
    \textbf{Search} & Search for a known string, pattern, or filename (e.g., \texttt{grep}, \texttt{rg}). \\
    \textbf{Extract} & Convert an artifact or extract content into an inspectable representation (e.g., \texttt{pdftotext}, \texttt{pdftoppm}, \texttt{tesseract}). \\
    \textbf{Inspect} & Inspect evidence that is already directly readable (e.g., image viewing, \texttt{cat}). \\
    \textbf{Taxonomy} & Inspect occurrence or phase-of-flight definitions in the CICTT taxonomy (e.g., \texttt{cat}, \texttt{grep}). \\
    \textbf{Submit} & Construct, validate, or submit the final structured prediction (e.g., file write, submit command). \\
    \textbf{Orchestrate} & Perform bookkeeping or environment management without directly targeting evidence (e.g., planning, task tracking, package installation). \\
    \bottomrule
  \end{tabularx}
\end{table}

\subsection{Behavioral Profile}

\begin{figure}[b]
  \centering
  \analysisfigure{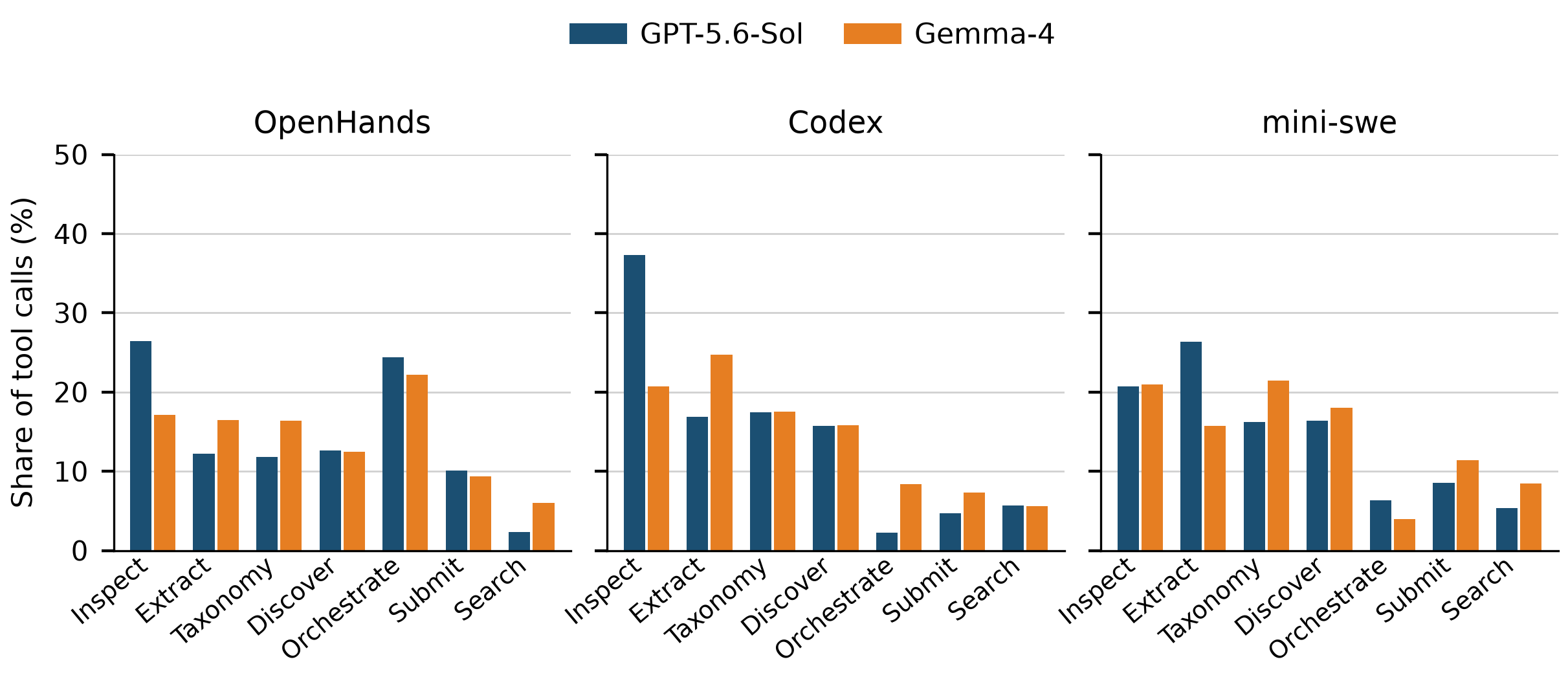}{Action-label profile.}
  \caption{Distribution of action labels for each model--scaffold combination.}
  \label{fig:action_profile}
\end{figure}

\paragraph{Action allocation.}
Figure~\ref{fig:action_profile} shows that action allocation is shaped jointly by the model backbone and the harness, rather than by either alone. The same harness supports noticeably different behavior across backbones: under Codex, GPT-5.6-Sol allocates a much larger share of actions to content inspection, whereas Gemma-4-31B allocates more to extraction; under Mini-SWE-Agent, GPT-5.6-Sol emphasizes extraction, while Gemma-4-31B allocates relatively more to taxonomy consultation and submission.

But even though behavior depends on both the model and the harness, the tools a harness provides can still influence how models allocate their effort. For example, OpenHands provides dedicated \texttt{think} and \texttt{task\_tracker} tools, whose calls we label as \texttt{Orchestrate}. Both models allocate a larger share of actions to orchestration under OpenHands. For Sol, this share is approximately 24\%, compared with 2--6\% under Codex and Mini-SWE-Agent. Despite this additional orchestration, Sol's tuple micro-F1 remains similar across harnesses (39.02--40.54\%; Table~\ref{tab:scores}). These tools may therefore redirect effort without a clear gain in coding performance.

\begin{figure}[htbp]
  \centering
  \begin{minipage}[t]{0.49\linewidth}
    \vspace{0pt}
    \centering
    \analysisfigure{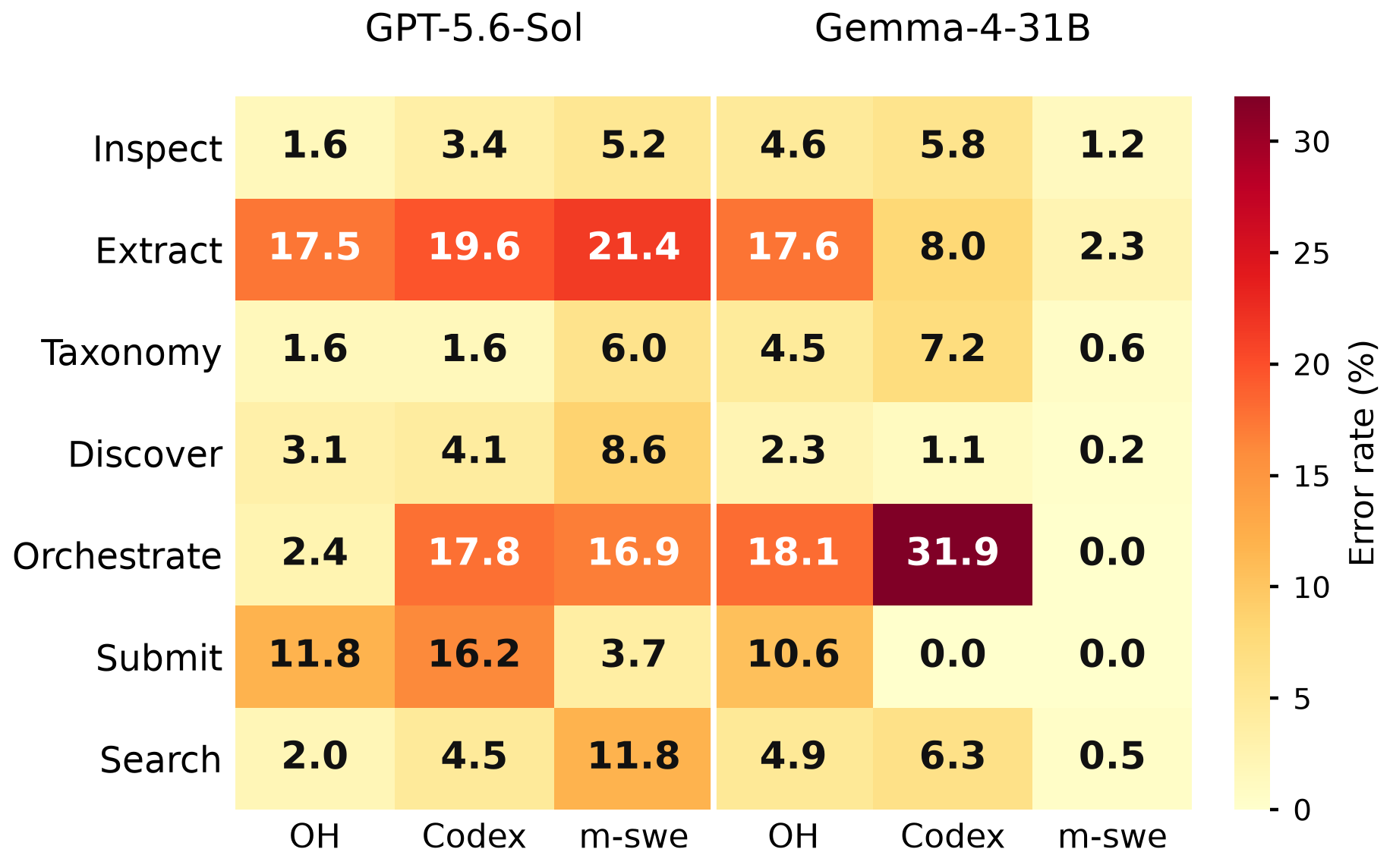}{Error rates by action type.}
    \caption{Error rates (\%) by action type for each model--scaffold configuration.}
    \label{fig:error_rate}
  \end{minipage}\hfill
  \begin{minipage}[t]{0.49\linewidth}
    \vspace{0pt}
    \centering
    \analysisfigure{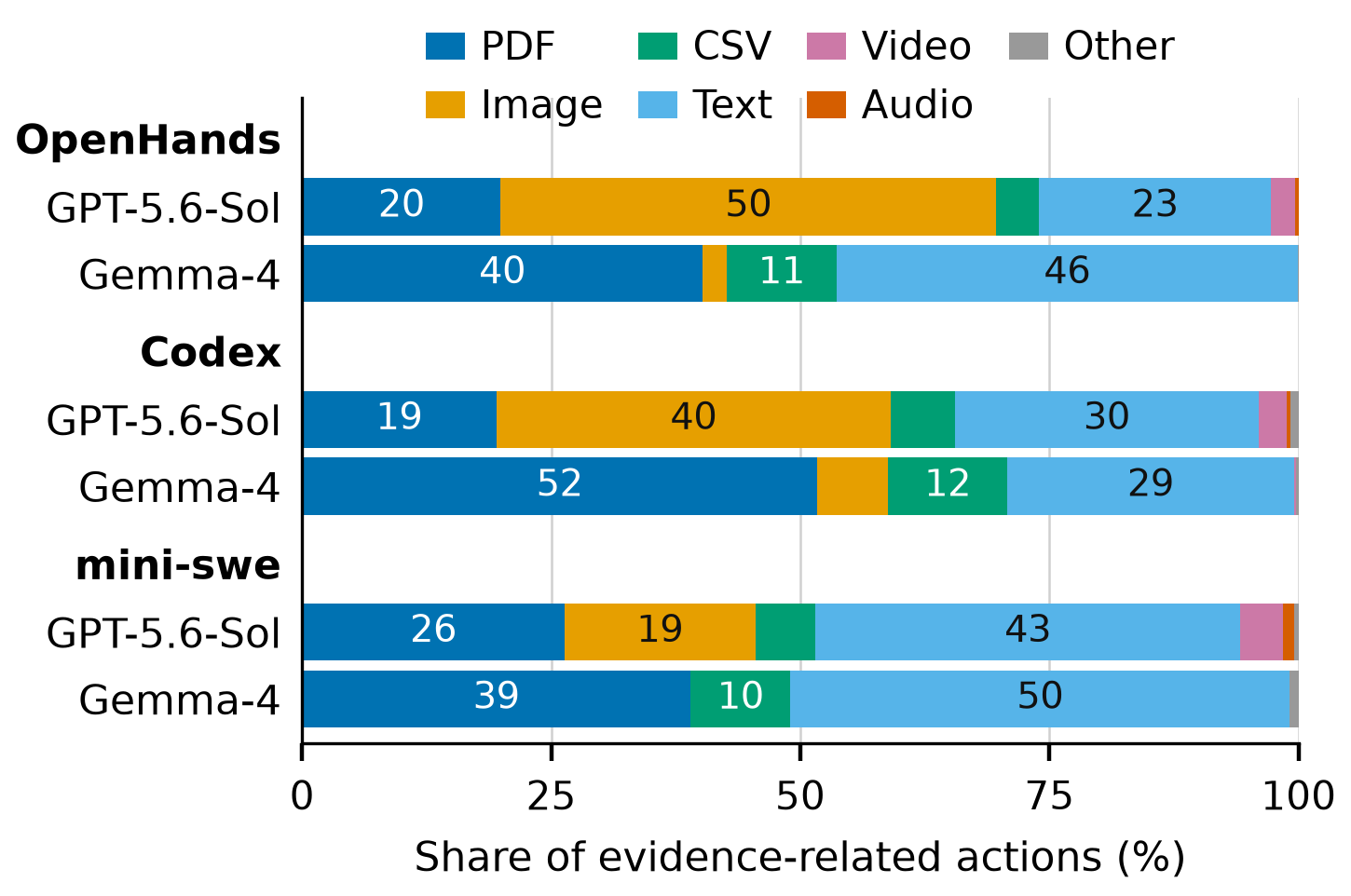}{Modality profile.}
    \caption{Distribution of modalities targeted by evidence-related actions.}
    \label{fig:modality_profile}
  \end{minipage}
\end{figure}

\paragraph{Execution errors.}
Execution errors can occur at any stage and include invalid paths, command failures, and missing dependencies that could be installed. These errors do not necessarily translate into worse final predictions. Despite error rates of approximately 17--21\% in extraction actions (Figure~\ref{fig:error_rate}), GPT-5.6-Sol achieves similar tuple micro-F1 across all three harnesses (39.02--40.54\%; Table~\ref{tab:scores}). Gemma likewise achieves its highest tuple micro-F1 under OpenHands despite orchestration and submission errors, many of which reflect environment and harness constraints. Agents recover from execution errors and continue the task. These comparisons suggest that execution-error rates alone do not explain the observed cross-harness performance differences.

\paragraph{Modality use and vision access.}
More image-targeting activity does not consistently accompany better event extraction (Figure~\ref{fig:modality_profile}; Table~\ref{tab:scores}). Sol achieves its highest tuple micro-F1 point estimate under Mini-SWE-Agent (40.54\%), which lacks a vision interface, compared with 40.49\% under Codex and 39.02\% under OpenHands. Image-targeting actions in Mini-SWE-Agent (Figure~\ref{fig:modality_profile}) reflect attempts to process image artifacts, not direct visual inspection. Gemma likewise reaches 32.83\% under Mini-SWE-Agent without any image, video, or audio actions, close to its 34.46\% under OpenHands. These results suggest that vision may not provide the expected advantage in final task performance, despite Sol tending to favor visual evidence when a vision interface is available.

\paragraph{Trajectory Structure}

\begin{figure}[b]
  \centering
  \analysisfigure{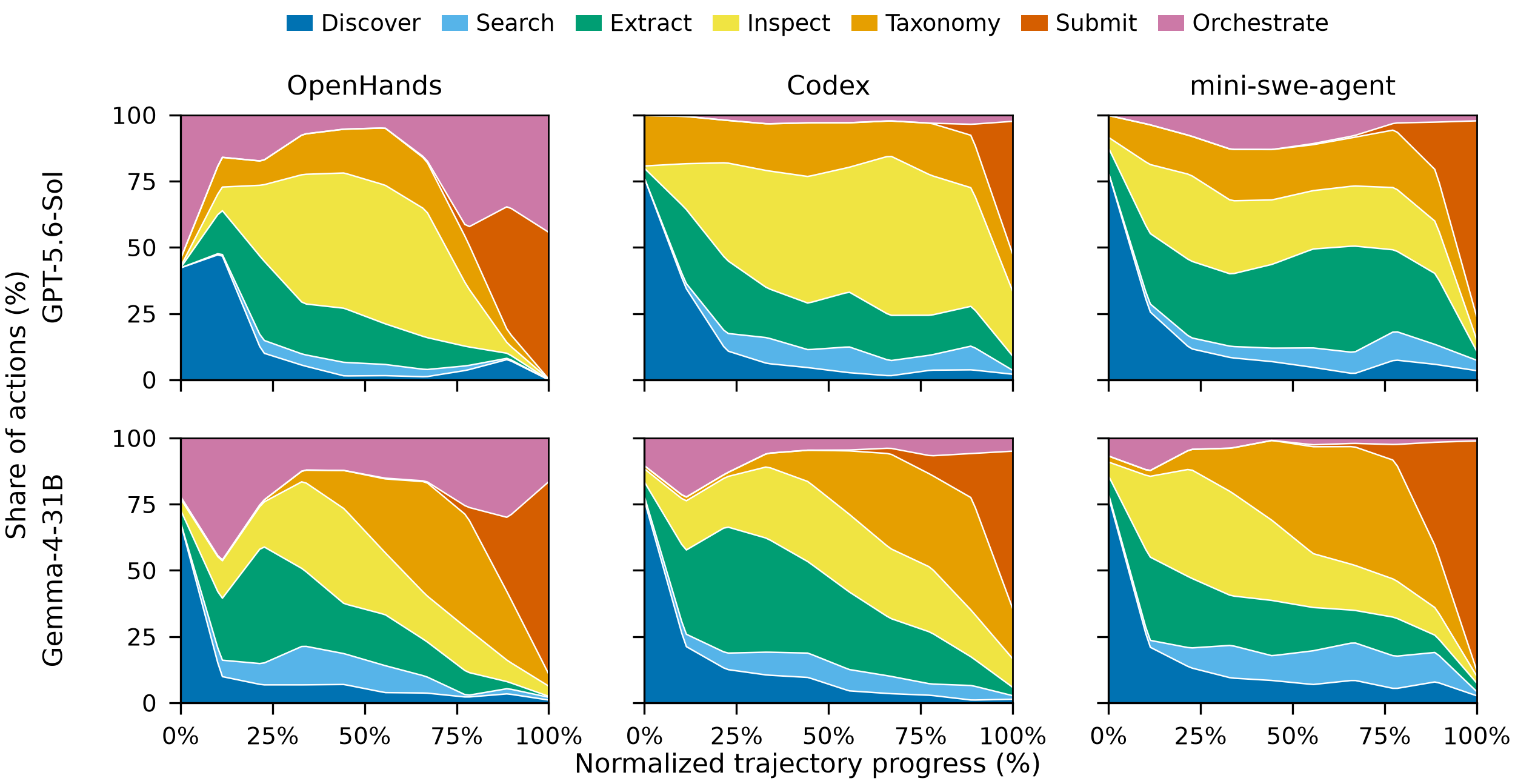}{Action label by normalized trajectory position.}
  \caption{Distribution of action labels within normalized trajectory-position deciles.}
  \label{fig:phase_position}
\end{figure}

Across all six configurations, agents follow a broadly similar workflow; what varies is how they allocate effort within it. We divide each trajectory into normalized position deciles and compute the distribution of action labels within each decile. Figure~\ref{fig:phase_position} shows the shared progression: agents first discover available files, then extract and inspect evidence, increasingly consult taxonomy definitions, and finally construct and submit their predictions. Harnesses influence the relative allocation and timing of these activities in model-dependent ways, but these differences do not consistently translate into better coding. Changing how agents organize their work does not necessarily improve the codes they ultimately predict.

\subsection{Processing Effort and Task Performance}

\begin{figure}[htbp]
  \centering
  \begin{minipage}{0.85\linewidth}
    \analysisfigure{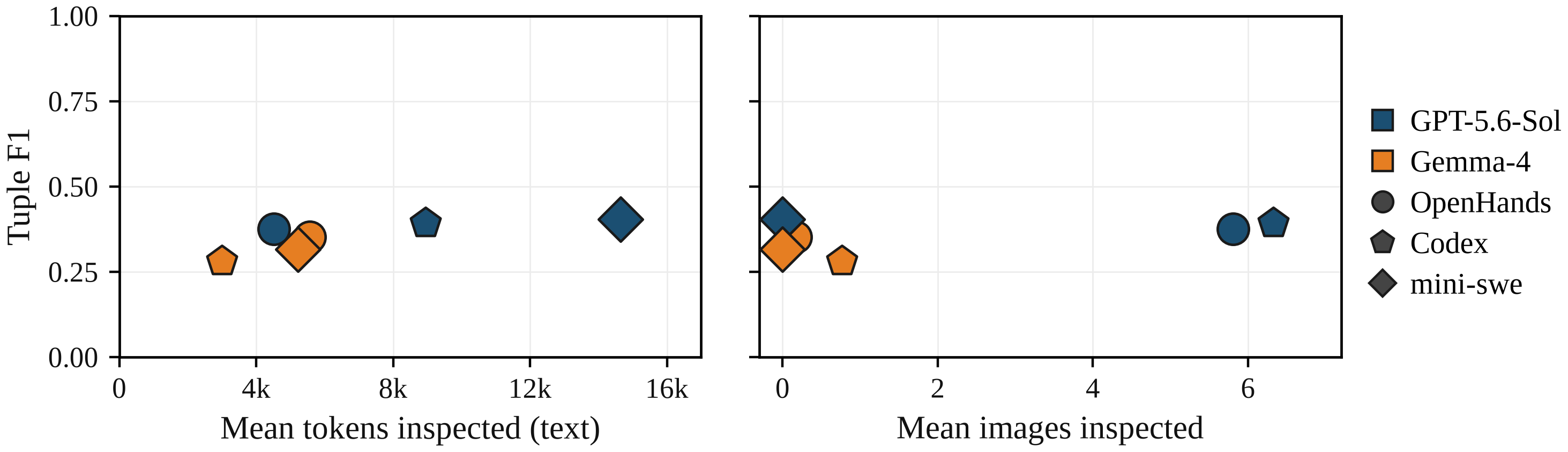}{Tuple F1 versus mean text tokens inspected and mean images inspected.}
  \end{minipage}
  \caption{Tuple F1 versus mean text tokens inspected (left) and mean images inspected (right) for the six model--harness configurations. Colors identify models and marker shapes identify harnesses. Text-token counts exclude image inspection.}
  \label{fig:effort_performance}
\end{figure}

\paragraph{More text, not consistently better codes.}
Inspection volume alone is a poor guide to coding performance in these comparisons. Sol inspects more than three times as much text under Mini-SWE-Agent as under OpenHands---approximately 14.7k versus 4.5k tokens per trial (Figure~\ref{fig:effort_performance}, left)---yet their tuple micro-F1 point estimates are close: 40.54\% and 39.02\% (Table~\ref{tab:scores}). Codex falls between them in text volume (8.9k tokens), but nearly matches Mini-SWE-Agent in score (40.49\%). For Gemma, similar text volumes under OpenHands and Mini-SWE-Agent accompany different scores, while Codex inspects less and scores lower. The relationship between inspection volume and coding performance is therefore not consistent across models and harnesses.

\paragraph{Text counts miss visual inspection.}
Agents also differ in how they inspect evidence, not just how much text they read. Sol inspects roughly six images per trial under OpenHands and Codex, compared with none under Mini-SWE-Agent, which lacks a vision interface (Figure~\ref{fig:effort_performance}, right). Gemma averages fewer than one image per trial under every harness. Sol's similar scores thus accompany two different approaches: more text without direct image inspection, or less text alongside images. These profiles reveal distinct ways of processing the same evidence, but no clear coding advantage for either approach in these comparisons.

\paragraph{Implication.}
Different ways of processing the same evidence do not consistently correspond to better coding in our evaluation. Behavioral profiling makes these differences visible, but their implications for prediction quality remain difficult to interpret. The profiles therefore complement final scores rather than provide a standalone ranking of evidence-processing strategies.

\section{Contributions, impact, and future directions}
\label{sec:contributions-impact-directions}

This work introduces aviation accident investigation records as a benchmark setting for evaluating generalist agents on realistic evidence-to-code workflows. The key contribution is not a new model, but a task formulation that requires agents to connect heterogeneous investigation evidence with standardized aviation safety taxonomies. By placing agents directly in raw NTSB docket environments, the evaluation is designed to expose failure modes associated with heterogeneous evidence exploration and domain-specific coding that are absent from cleaner classification settings.

More broadly, this work pushes agent evaluation toward complex, multi-step tasks in safety-critical domains. Aviation accident investigation requires agents to inspect heterogeneous evidence, determine which artifacts matter, reconcile partial signals across files, and apply domain-specific coding rules with precision. The results show that current generalist agents still struggle with this kind of evidence-grounded taxonomy following. Behavioral profiling is a second contribution: it reveals substantial variation in action allocation, processing effort, modality use, and execution errors within a broadly shared workflow. These differences are difficult to interpret in relation to final F1: more processing, greater use of vision, or fewer execution errors do not consistently correspond to better coding. Persistent errors in the gold-narrative ablation suggest that interpreting evidence and selecting taxonomy codes remain substantial model-level challenges.

The broader impact of this work is therefore twofold. For AI research, it provides a public, realistic testbed for studying tool-using agents under conditions closer to high-stakes professional analysis: messy inputs, domain rules, heterogeneous files, and expert-coded targets. For aviation safety and other safety-critical domains, including energy, rail, health care, and space manufacturing, it points to the long-term possibility of expert-assistive systems that could help organize evidence, surface relevant events, and support large-scale safety monitoring. We do not view this as replacing investigators or safety analysts; rather, the benchmark helps measure the gap between current agents and the reliability required for such assistance.

These findings also suggest future directions. One direction is to explore improvements in how models can map evidence better and apply fine-grained taxonomy definitions, alongside changes to orchestration and evidence processing. Evaluation should move beyond aggregate F1 scores toward more diagnostic measures that separate evidence discovery, evidence interpretation, taxonomy selection, and phase assignment. Larger versions of the benchmark could include more complex investigations, especially cases with much larger dockets, and the task could be expanded to additional coding dimensions such as causal factors, environmental conditions, operational context, damage, and contributing factors.

\section{Conclusion}

Our evaluation shows that generalist terminal-use agents can explore and process heterogeneous aviation investigation evidence, but reliably converting that evidence into standardized safety codes remains difficult. On 134 NTSB cases, the strongest raw-evidence system reaches 40.54\% tuple micro-F1. Providing consolidated investigator narratives improves performance, yet substantial coding error remains even when raw-evidence processing is simplified. Behavioral profiling reveals substantial variation in how models and harnesses explore and process the same investigation evidence. These differences do not consistently correspond to coding performance, and which behaviors support more accurate predictions remains difficult to interpret. Together, these results motivate more diagnostic evaluation of evidence discovery, evidence interpretation, and code selection, while the interventions needed to improve each component remain an open question. Aviation accident records provide a realistic testbed for pursuing that progress in safety-analysis tasks within and beyond aviation.

\section*{Limitations}

Our evaluation focuses on only one small part of aviation accident coding: reconstructing the sequence of aircraft events as occurrence--phase pairs. Full accident coding involves many additional dimensions, including aircraft, environmental, operational, injury, damage, causal, contributing-factor, and metadata fields. These dimensions are outside the scope of this evaluation, so our results should not be interpreted as a complete assessment of an agent's ability to perform full-scale accident coding.

This is also not a deployment-level evaluation. We study whether current generalist agents can extract standardized event sequences from heterogeneous accident evidence in a controlled sandbox. We also do not test multi-run consistency, so the results do not measure how stable each agent's coding decisions are across repeated runs on the same case. Operational use would require additional safeguards, including expert review, calibration against agency-specific procedures, robustness testing across a broader range of accident types and docket sizes, and explicit controls for privacy, security, traceability, and accountability.

Finally, our evaluation depends on investigator-annotated reference labels. Although these labels are produced by domain experts and are the best available target for this task, human annotation can still contain errors, omissions, or reasonable disagreements, especially when evidence is incomplete or taxonomy boundaries are subtle. Reported scores should therefore be understood as agreement with the available annotations rather than an absolute measure of factual correctness.

\clearpage
\bibliographystyle{plainnat}
\bibliography{custom}

@article{TANGUY201680,
title = {Natural language processing for aviation safety reports: From classification to interactive analysis},
journal = {Computers in Industry},
volume = {78},
pages = {80-95},
year = {2016},
note = {Natural Language Processing and Text Analytics in Industry},
issn = {0166-3615},
doi = {https://doi.org/10.1016/j.compind.2015.09.005},
url = {https://www.sciencedirect.com/science/article/pii/S0166361515300464},
author = {Ludovic Tanguy and Nikola Tulechki and Assaf Urieli and Eric Hermann and Céline Raynal}
}

@article{ZHANG2021105390,
title = {Sequential deep learning from NTSB reports for aviation safety prognosis},
journal = {Safety Science},
volume = {142},
pages = {105390},
year = {2021},
issn = {0925-7535},
doi = {https://doi.org/10.1016/j.ssci.2021.105390},
url = {https://www.sciencedirect.com/science/article/pii/S0925753521002344},
author = {Xiaoge Zhang and Prabhakar Srinivasan and Sankaran Mahadevan}
}

@manual{icao_annex13,
  title        = {Annex 13 to the Convention on International Civil Aviation: Aircraft Accident and Incident Investigation},
  author       = {{ICAO}},
  organization = {International Civil Aviation Organization},
  edition      = {Thirteenth},
  year         = {2024},
  address      = {Montréal, Canada},
  url          = {https://www.icao.int/sites/default/files/postalhistory/annex_13_aircraft_accident_and_incident_investigation.htm}
}

@misc{icao_adrep_taxonomy,
  title        = {Accident/Incident Data Reporting Taxonomy},
  author       = {{ICAO}},
  organization = {International Civil Aviation Organization},
  year         = {2026},
  url          = {https://www.icao.int/safety/AIG/taxonomy},
  note         = {Accessed: 2026-05-24}
}

@misc{ntsb_investigative_process,
  title        = {The Investigative Process},
  author       = {{NTSB}},
  organization = {National Transportation Safety Board},
  year         = {2026},
  url          = {https://www.ntsb.gov/investigations/process/Pages/default.aspx},
  note         = {Accessed: 2026-05-24}
}

@manual{ntsb_aviation_coding_manual,
  title        = {Aviation Coding Manual},
  author       = {{NTSB}},
  organization = {National Transportation Safety Board},
  year         = {1999},
  address      = {Washington, DC},
  url          = {https://www.ntsb.gov/GILS/Documents/codman.pdf}
}

@manual{ntsb_investigation_manual,
  title        = {Major Investigations Manual},
  author       = {{NTSB}},
  organization = {National Transportation Safety Board},
  year         = {2002},
  address      = {Washington, DC},
  url          = {https://www.ntsb.gov/about/Documents/MajorInvestigationsManual.pdf}
}

@misc{wang2024executablecodeactionselicit,
      title={Executable Code Actions Elicit Better LLM Agents}, 
      author={Xingyao Wang and Yangyi Chen and Lifan Yuan and Yizhe Zhang and Yunzhu Li and Hao Peng and Heng Ji},
      year={2024},
      eprint={2402.01030},
      archivePrefix={arXiv},
      primaryClass={cs.CL},
      url={https://arxiv.org/abs/2402.01030}, 
}

@misc{wang2024mineruopensourcesolutionprecise,
      title={MinerU: An Open-Source Solution for Precise Document Content Extraction}, 
      author={Bin Wang and Chao Xu and Xiaomeng Zhao and Linke Ouyang and Fan Wu and Zhiyuan Zhao and Rui Xu and Kaiwen Liu and Yuan Qu and Fukai Shang and Bo Zhang and Liqun Wei and Zhihao Sui and Wei Li and Botian Shi and Yu Qiao and Dahua Lin and Conghui He},
      year={2024},
      eprint={2409.18839},
      archivePrefix={arXiv},
      primaryClass={cs.CV},
      url={https://arxiv.org/abs/2409.18839}, 
}

@misc{zhang2026documentparsingunveiledtechniques,
      title={Document Parsing Unveiled: Techniques, Challenges, and Prospects for Structured Information Extraction}, 
      author={Qintong Zhang and Bin Wang and Victor Shea-Jay Huang and Junyuan Zhang and Zhengren Wang and Hao Liang and Conghui He and Wentao Zhang},
      year={2026},
      eprint={2410.21169},
      archivePrefix={arXiv},
      primaryClass={cs.MM},
      url={https://arxiv.org/abs/2410.21169}, 
}

@misc{liu2025agentbenchevaluatingllmsagents,
      title={AgentBench: Evaluating LLMs as Agents}, 
      author={Xiao Liu and Hao Yu and Hanchen Zhang and Yifan Xu and Xuanyu Lei and Hanyu Lai and Yu Gu and Hangliang Ding and Kaiwen Men and Kejuan Yang and Shudan Zhang and Xiang Deng and Aohan Zeng and Zhengxiao Du and Chenhui Zhang and Sheng Shen and Tianjun Zhang and Yu Su and Huan Sun and Minlie Huang and Yuxiao Dong and Jie Tang},
      year={2025},
      eprint={2308.03688},
      archivePrefix={arXiv},
      primaryClass={cs.AI},
      url={https://arxiv.org/abs/2308.03688}, 
}

@misc{mialon2023gaiabenchmarkgeneralai,
      title={GAIA: a benchmark for General AI Assistants}, 
      author={Grégoire Mialon and Clémentine Fourrier and Craig Swift and Thomas Wolf and Yann LeCun and Thomas Scialom},
      year={2023},
      eprint={2311.12983},
      archivePrefix={arXiv},
      primaryClass={cs.CL},
      url={https://arxiv.org/abs/2311.12983}, 
}

@misc{jimenez2024swebenchlanguagemodelsresolve,
      title={SWE-bench: Can Language Models Resolve Real-World GitHub Issues?}, 
      author={Carlos E. Jimenez and John Yang and Alexander Wettig and Shunyu Yao and Kexin Pei and Ofir Press and Karthik Narasimhan},
      year={2024},
      eprint={2310.06770},
      archivePrefix={arXiv},
      primaryClass={cs.CL},
      url={https://arxiv.org/abs/2310.06770}, 
}

@misc{xie2024osworldbenchmarkingmultimodalagents,
      title={OSWorld: Benchmarking Multimodal Agents for Open-Ended Tasks in Real Computer Environments}, 
      author={Tianbao Xie and Danyang Zhang and Jixuan Chen and Xiaochuan Li and Siheng Zhao and Ruisheng Cao and Toh Jing Hua and Zhoujun Cheng and Dongchan Shin and Fangyu Lei and Yitao Liu and Yiheng Xu and Shuyan Zhou and Silvio Savarese and Caiming Xiong and Victor Zhong and Tao Yu},
      year={2024},
      eprint={2404.07972},
      archivePrefix={arXiv},
      primaryClass={cs.AI},
      url={https://arxiv.org/abs/2404.07972}, 
}

@misc{zhou2024webarenarealisticwebenvironment,
      title={WebArena: A Realistic Web Environment for Building Autonomous Agents}, 
      author={Shuyan Zhou and Frank F. Xu and Hao Zhu and Xuhui Zhou and Robert Lo and Abishek Sridhar and Xianyi Cheng and Tianyue Ou and Yonatan Bisk and Daniel Fried and Uri Alon and Graham Neubig},
      year={2024},
      eprint={2307.13854},
      archivePrefix={arXiv},
      primaryClass={cs.AI},
      url={https://arxiv.org/abs/2307.13854}, 
}

@article{fielding2011ntsb_systemic_risk,
  title   = {The National Transportation Safety Board: A Model for Systemic Risk Management},
  author  = {Fielding, Eric and Lo, Andrew W. and Yang, Jian Helen},
  journal = {Journal of Investment Management},
  year    = {2011},
  volume  = {9},
  number  = {1},
  url     = {https://ssrn.com/abstract=1695781},
  doi     = {10.2139/ssrn.1695781}
}

@misc{wang2026openhandssoftwareagentsdk,
      title={The OpenHands Software Agent SDK: A Composable and Extensible Foundation for Production Agents}, 
      author={Xingyao Wang and Simon Rosenberg and Juan Michelini and Calvin Smith and Hoang Tran and Engel Nyst and Rohit Malhotra and Xuhui Zhou and Valerie Chen and Robert Brennan and Graham Neubig},
      year={2026},
      eprint={2511.03690},
      archivePrefix={arXiv},
      primaryClass={cs.SE},
      url={https://arxiv.org/abs/2511.03690}, 
}

@inproceedings{koehn-2004-statistical,
    title = "Statistical Significance Tests for Machine Translation Evaluation",
    author = "Koehn, Philipp",
    editor = "Lin, Dekang  and
      Wu, Dekai",
    booktitle = "Proceedings of the 2004 Conference on Empirical Methods in Natural Language Processing",
    month = jul,
    year = "2004",
    address = "Barcelona, Spain",
    publisher = "Association for Computational Linguistics",
    url = "https://aclanthology.org/W04-3250/",
    pages = "388--395"
}

@inproceedings{bestgen-2022-please,
    title = "Please, Don{'}t Forget the Difference and the Confidence Interval when Seeking for the State-of-the-Art Status",
    author = "Bestgen, Yves",
    editor = "Calzolari, Nicoletta  and
      B{\'e}chet, Fr{\'e}d{\'e}ric  and
      Blache, Philippe  and
      Choukri, Khalid  and
      Cieri, Christopher  and
      Declerck, Thierry  and
      Goggi, Sara  and
      Isahara, Hitoshi  and
      Maegaard, Bente  and
      Mariani, Joseph  and
      Mazo, H{\'e}l{\`e}ne  and
      Odijk, Jan  and
      Piperidis, Stelios",
    booktitle = "Proceedings of the Thirteenth Language Resources and Evaluation Conference",
    month = jun,
    year = "2022",
    address = "Marseille, France",
    publisher = "European Language Resources Association",
    url = "https://aclanthology.org/2022.lrec-1.640/",
    pages = "5956--5962"
}

@misc{Harbor_Framework,
  author = {{Harbor Framework Team}},
  title  = {{Harbor: A framework for evaluating and optimizing agents and models in container environments}},
  year   = {2026},
  doi    = {10.5281/zenodo.20953922},
  url    = {https://doi.org/10.5281/zenodo.20953922}
}

@misc{bechard2026terminalagentssufficeenterprise,
      title={Terminal Agents Suffice for Enterprise Automation},
      author={Patrice Bechard and Orlando Marquez Ayala and Emily Chen and Jordan Skelton and Sagar Davasam and Srinivas Sunkara and Vikas Yadav and Sai Rajeswar},
      year={2026},
      eprint={2604.00073},
      archivePrefix={arXiv},
      primaryClass={cs.SE},
      url={https://arxiv.org/abs/2604.00073},
}

@misc{merrill2026terminalbenchbenchmarkingagentshard,
      title={{Terminal-Bench}: Benchmarking Agents on Hard, Realistic Tasks in Command Line Interfaces},
      author={Mike A. Merrill and Alexander G. Shaw and Nicholas Carlini and Boxuan Li and Harsh Raj and Ivan Bercovich and Lin Shi and Jeong Yeon Shin and Thomas Walshe and E. Kelly Buchanan and Junhong Shen and Guanghao Ye and Haowei Lin and Jason Poulos and Maoyu Wang and Marianna Nezhurina and Jenia Jitsev and Di Lu and Orfeas Menis Mastromichalakis and Zhiwei Xu and Zizhao Chen and Yue Liu and Robert Zhang and Leon Liangyu Chen and Anurag Kashyap and Jan-Lucas Uslu and Jeffrey Li and Jianbo Wu and Minghao Yan and Song Bian and Vedang Sharma and Ke Sun and Steven Dillmann and Akshay Anand and Andrew Lanpouthakoun and Bardia Koopah and Changran Hu and Etash Guha and Gabriel H. S. Dreiman and Jiacheng Zhu and Karl Krauth and Li Zhong and Niklas Muennighoff and Robert Amanfu and Shangyin Tan and Shreyas Pimpalgaonkar and Tushar Aggarwal and Xiangning Lin and Xin Lan and Xuandong Zhao and Yiqing Liang and Yuanli Wang and Zilong Wang and Changzhi Zhou and David Heineman and Hange Liu and Harsh Trivedi and John Yang and Junhong Lin and Manish Shetty and Michael Yang and Nabil Omi and Negin Raoof and Shanda Li and Terry Yue Zhuo and Wuwei Lin and Yiwei Dai and Yuxin Wang and Wenhao Chai and Shang Zhou and Dariush Wahdany and Ziyu She and Jiaming Hu and Zhikang Dong and Yuxuan Zhu and Sasha Cui and Ahson Saiyed and Arinbj{\"o}rn Kolbeinsson and Jesse Hu and Christopher Michael Rytting and Ryan Marten and Yixin Wang and Alex Dimakis and Andy Konwinski and Ludwig Schmidt},
      year={2026},
      eprint={2601.11868},
      archivePrefix={arXiv},
      primaryClass={cs.SE},
      url={https://arxiv.org/abs/2601.11868},
}

@misc{feng2026longclibenchpreliminarybenchmarkstudy,
      title={{LongCLI-Bench}: A Preliminary Benchmark and Study for Long-horizon Agentic Programming in Command-Line Interfaces},
      author={Yukang Feng and Jianwen Sun and Zelai Yang and Jiaxin Ai and Chuanhao Li and Zizhen Li and Fanrui Zhang and Kang He and Rui Ma and Jifan Lin and Jie Sun and Yang Xiao and Sizhuo Zhou and Wenxiao Wu and Yiming Liu and Pengfei Liu and Yu Qiao and Shenglin Zhang and Kaipeng Zhang},
      year={2026},
      eprint={2602.14337},
      archivePrefix={arXiv},
      primaryClass={cs.SE},
      url={https://arxiv.org/abs/2602.14337},
}

@misc{chen2026tuabench,
      title={{TUA-Bench}: A Benchmark for General-Purpose Terminal-Use Agents},
      author={Shoufa Chen and Luyuan Wang and Xuan Yang and Zhiheng Liu and Yuren Cong and Yuanfeng Ji and Feiyan Zhou and Xiaohui Zhang and Fanny Yang and Belinda Zeng},
      year={2026},
      eprint={2606.28480},
      archivePrefix={arXiv},
      primaryClass={cs.SE},
      url={https://arxiv.org/abs/2606.28480},
}

@misc{openai2025codexcli,
  author       = {{OpenAI}},
  title        = {{Codex CLI}},
  year         = {2025},
  howpublished = {\url{https://github.com/openai/codex}},
  note         = {Open-source terminal coding agent. Accessed September 6, 2026}
}

@inproceedings{yang2024sweagent,
  title     = {{SWE-agent}: Agent-Computer Interfaces Enable Automated Software Engineering},
  author    = {John Yang and Carlos E Jimenez and Alexander Wettig and Kilian Lieret and Shunyu Yao and Karthik R Narasimhan and Ofir Press},
  booktitle = {The Thirty-eighth Annual Conference on Neural Information Processing Systems},
  year      = {2024},
  url       = {https://arxiv.org/abs/2405.15793}
}

@misc{ntsb_website_policies,
  author       = {{National Transportation Safety Board}},
  title        = {{Website Policies: Reproduction of Materials}},
  howpublished = {\url{https://www.ntsb.gov/about/Pages/Website-Policies.aspx}},
  note         = {Accessed September 6, 2026}
}

@misc{icao_website_terms,
  author       = {{International Civil Aviation Organization}},
  title        = {{Terms and Conditions}},
  howpublished = {\url{https://www.icao.int/terms-and-conditions}},
  note         = {Accessed September 6, 2026}
}

@misc{harbor_license,
  author       = {{Harbor contributors}},
  title        = {{Harbor: Apache License 2.0}},
  howpublished = {\url{https://github.com/harbor-framework/harbor/blob/main/LICENSE}},
  note         = {Accessed September 6, 2026}
}

@misc{codex_cli_license,
  author       = {{OpenAI}},
  title        = {{Codex CLI: Apache License 2.0}},
  howpublished = {\url{https://github.com/openai/codex/blob/main/LICENSE}},
  note         = {Accessed September 6, 2026}
}

@misc{openhands_sdk_license,
  author       = {{OpenHands contributors}},
  title        = {{OpenHands Software Agent SDK: MIT License}},
  howpublished = {\url{https://github.com/OpenHands/software-agent-sdk/blob/main/LICENSE}},
  note         = {Accessed September 6, 2026}
}

@misc{mini_swe_agent_license,
  author       = {{Mini-SWE-Agent contributors}},
  title        = {{Mini-SWE-Agent: MIT License}},
  howpublished = {\url{https://github.com/SWE-agent/mini-swe-agent/blob/main/LICENSE.md}},
  note         = {Accessed September 6, 2026}
}

@misc{gemma4_model_card,
  author       = {{Google DeepMind}},
  title        = {{Gemma 4 Model Card}},
  howpublished = {\url{https://ai.google.dev/gemma/docs/core/model_card_4}},
  note         = {Accessed September 6, 2026}
}

\clearpage
\appendix

\section*{Appendix overview}

The appendix provides additional context for readers, methodological details needed to recreate the experiments, reference material for interpreting the label space, and qualitative examples that support the main paper. It is organized as follows:

\begin{itemize}
    \item Appendix~\ref{app:artifact-licenses-terms} describes source licenses, access terms, and code availability.
    \item Appendix~\ref{app:data-construction} describes the data sources and dataset construction process.
    \item Appendix~\ref{app:taxonomy-code-lists} details the occurrence and phase-of-flight taxonomy codes used in the task.
    \item Appendix~\ref{app:prompt-schema} provides the full agent prompt and required output schema.
    \item Appendix~\ref{app:experimental-details} describes the experimental settings.
    \item Appendix~\ref{app:compute-resources} describes compute resources and usage.
    \item Appendix~\ref{app:case-walkthroughs} presents agent case studies that illustrate common failure modes.

\end{itemize}

\section{Artifact licenses and terms}
\label{app:artifact-licenses-terms}

The evaluation uses NTSB records and CAROL exports, ICAO/CICTT taxonomy resources, and third-party software and models. We do not claim ownership of these assets or release the underlying source documents or model weights.

\paragraph{Investigation records.}
NTSB's Website Policies place material prepared by its staff in their official duties in the public domain, unless otherwise noted. Third-party copyrighted material included in a docket retains its copyright; public availability does not itself grant permission for reuse \citep{ntsb_website_policies}.

\paragraph{Taxonomy resources.}
ICAO-hosted materials are subject to ICAO's Terms and Conditions and any document-specific notices, not a blanket open-data license. Those terms permit personal, non-commercial copying subject to restrictions on redistribution and derivative works \citep{icao_website_terms}.

\paragraph{Frameworks and scaffolds.}
Harbor and Codex CLI use the Apache License 2.0; the OpenHands Software Agent SDK and Mini-SWE-Agent use the MIT License \citep{harbor_license,codex_cli_license,openhands_sdk_license,mini_swe_agent_license}.

\paragraph{Models and hosted services.}
Gemma-4-31B is released under the Apache License 2.0 \citep{gemma4_model_card}. Hosted model access is governed separately by the API provider's agreement; the Codex CLI software license does not license GPT-5.6-Sol service access.

\section{Data source and dataset construction}
\label{app:data-construction}

\subsection{Data source}

NTSB case records are the product of a staged investigative workflow rather than a single narrative source. During an investigation, specialists gather and analyze heterogeneous evidence such as wreckage observations, maintenance records, flight logs, interviews, weather information, recorder data, photographs, and operational records \citep{ntsb_investigative_process,ntsb_investigation_manual}. In larger investigations, this work is divided across technical groups, whose factual reports document domain-specific evidence before the Board-level final report synthesizes facts, analysis, findings, probable cause, and safety recommendations \citep{ntsb_investigation_manual,fielding2011ntsb_systemic_risk}. The public accident docket therefore represents an intermediate evidentiary layer: it contains the factual reports and supporting materials investigators considered in developing probable cause, while the final report provides the later analytical synthesis. The source is also live rather than static: NTSB continues to investigate and annotate new aviation cases, adding nearly a thousand records per year. This distinction is important for our task because standardized event codes are downstream abstractions of the investigation. Assigning them requires analysis of the raw evidence and expert judgment about how observed aircraft events and phases of flight should be represented in the taxonomy \citep{ntsb_aviation_coding_manual,icao_adrep_taxonomy}.

\subsection{Evidence docket data}
The docket files combine several kinds of evidence rather than a single document type. A case may contain narrative reports, investigator forms, scanned exhibits, maintenance and weather records, photographs, maps, tabular attachments, geospatial traces, audio or video, and compressed collections of supplemental material. These artifacts differ not only in file format but also in their evidentiary role: some summarize the accident chronology, while others provide indirect clues about aircraft configuration, environmental conditions, damage, or operational context. As a result, the extraction problem is not merely optical character recognition or PDF parsing, but deciding which artifacts matter for a particular event-code decision and how to reconcile partial signals across them.

This heterogeneity makes fixed preprocessing brittle. Modern document-parsing systems are improving rapidly, but even pipeline-oriented work identifies forms, tables, figures, and other complex page layouts as persistent challenges for reliable extraction \citep{wang2024mineruopensourcesolutionprecise,zhang2026documentparsingunveiledtechniques}. Aviation dockets compound this difficulty because relevant evidence can appear in different modalities and in different places across cases. A parser tuned for clean reports may miss handwritten forms, embedded tables, image-only exhibits, or attachments whose importance is only clear after reading other files. We therefore treat the docket itself as the input environment, rather than assuming a single canonical text representation produced by a fixed preprocessing stage.

\subsection{Dataset construction}
We export completed investigations from the past decade through the NTSB CAROL database. The exports contain structured case metadata and investigator-annotated sequences of events, including both internal NTSB codes and their corresponding CICTT codes.

We sample investigations across major CICTT occurrence category groups to cover diverse accident types while limiting docket size to keep the evaluation computationally manageable. The resulting dataset contains 134 investigations, with an average of 9.6 evidence files per docket and a maximum of 47.

For each selected investigation, we download the associated evidence files from the public NTSB docket and use the annotated event sequences from CAROL to construct the reference labels.

\section{Taxonomies}
\label{app:taxonomy-code-lists}

The CICTT taxonomy was developed by the CAST/ICAO Common Taxonomy Team to provide shared definitions for aviation accident and incident reporting. It is intended to help organizations compare safety issues across reporting systems, jurisdictions, and data sources. The taxonomy resources cover several parts of aviation safety coding, including occurrence categories and phase of flight \citep{icao_adrep_taxonomy}.

The source NTSB annotations are more fine-grained than the label space used in our evaluation. The NTSB-specific fields contain 96 occurrence names and 48 phase names; we were able to map all 96 occurrence names and 47 of the phase names to 36 occurrence and 13 phase CICTT codes.

\subsection{Occurrence codes}

The occurrence taxonomy distinguishes broad accident patterns using short codes and category-specific usage rules. The examples below illustrate the level of definition and boundary guidance:

\paragraph{Loss of control--ground (LOC--G).}
Loss of aircraft control while the aircraft is on the ground.

\textit{Usage notes.}
Use this code only for non-airborne phases of flight, including ground and surface operations. Loss of control may result from a contaminated runway or taxiway, such as rain, snow, ice, or slush. LOC--G may also co-occur with other coded events: for example, a loss of control caused by a powerplant failure, non-powerplant failure, runway incursion, or wildlife encounter should be coded with both LOC--G and the relevant companion category, such as SCF--PP, SCF--NP, RI, or WILD. Do not use LOC--G when a mechanical failure rendered the aircraft uncontrollable. Rotorcraft events during sloping-ground or moving-helideck operations, including dynamic rollover and ground resonance, are included in this category.

\paragraph{Abnormal runway contact (ARC).}
Any landing or takeoff involving abnormal runway or landing-surface contact.

\textit{Usage notes.}
Use this code for events such as hard or heavy landings, long or fast landings, off-center landings, crabbed landings, nose-wheel-first touchdown, tail strikes, and wingtip or nacelle strikes. Gear-up landings are also recorded as ARC; however, if a system or component failure led to the gear-up landing, the event should also be coded under the appropriate system/component failure category. Do not use ARC for runway contact after a loss of control, such as runway contact after takeoff. Gear collapse during the takeoff run or landing roll is not included unless one of the ARC conditions above is met.

\subsection{Phase-of-flight codes}

Phase-of-flight codes identify when an occurrence happened during the aircraft's history of flight. The examples below illustrate how broad phase codes are defined using operational boundaries:

\paragraph{Takeoff (TOF).}
From the application of takeoff power, through rotation, and to an altitude of 35 feet above runway elevation.

\textit{Subphases.}
Takeoff covers the application of takeoff power through rotation and to 35 feet above runway elevation, or until gear-up selection, whichever comes first. Rejected takeoff covers the period after the decision to abort has been made until the aircraft begins to taxi from the runway.

\textit{Usage notes.}
Landback during rotorcraft operations is considered a rejected takeoff. For rotorcraft, takeoff may include rearward helicopter flight and is also subject to achieving a positive climb gradient and an appropriate takeoff safety speed specified in the Helicopter Flight Manual. For unmanned aircraft systems, TOF includes launch from any system or method, including catapult launch.

\paragraph{Landing (LDG).}
From the beginning of the landing flare until the aircraft exits the landing runway, comes to a stop on the runway, or when power is applied for takeoff in the case of a touch-and-go landing.

\textit{Subphases.}
Flare covers the transition from nose-low to nose-up attitude just before landing until touchdown. Landing roll covers the period after touchdown until the aircraft exits the landing runway or comes to a stop, whichever occurs first. Aborted landing after touchdown covers an attempt to get airborne after touchdown, whether successful or not, but excludes the takeoff portion of a touch-and-go.

\textit{Usage notes.}
For rotorcraft, LDG includes both vertical and running landings. For unmanned aircraft, LDG includes non-conventional landing or recovery methods, such as use of a cable or parachute, inducing a deep stall, or other recovery methods.

\textbf{Source.}
The CICTT taxonomy page provides detailed lists of the developed taxonomies. The two PDF files used for our occurrence and phase codes include the corresponding code lists and usage instructions \citep{icao_adrep_taxonomy}.

\section{Agent prompt and output schema}
\label{app:prompt-schema}

The following is the full agent prompt used in the evaluation, including the required output path and JSON schema.

\subsection{Full agent prompt}
\begin{Verbatim}[breaklines=true,fontsize=\small]
You are given aviation accident evidence under `/inputs/` and CICTT taxonomy
references under `/opt/cictt_taxonomy/`.

Investigate the evidence in depth and reconstruct the occurrence sequence
for each aircraft. For every distinct supported event, assign the appropriate
CICTT occurrence category and phase-of-flight code.

Use the supplied evidence and taxonomy files rather than relying on assumed
CICTT definitions. Do not include events that are unsupported by the evidence.

Use Python as needed to build evidence-specific extraction, parsing, transformation,
or analysis workflows for diverse and heterogeneous evidence formats encountered during the investigation.

Inputs:
- `/inputs/`: accident evidence
- `/opt/cictt_taxonomy/occurrences/`: CICTT occurrence definitions
- `/opt/cictt_taxonomy/phase_of_flight/`: phase-of-flight definitions

Requirements:
- Inspect the available evidence.
- Capture distinct events in chronological order.
- For multi-aircraft accidents, produce a separate sequence for each aircraft.
- Use CICTT short codes from the supplied taxonomy.
- Keep `/inputs/` unchanged.

Required output:
- `/app/artifacts/final_answer.json`

The JSON must have the form:

{
  "vehicles": [
    {
      "vehicle_num": 1,
      "events": [
        {
          "sequence_number": 1,
          "occurrence_code": "<CICTT code>",
          "phase_code": "<phase code>"
        }
      ]
    }
  ]
}

`sequence_number` must start at 1 for each aircraft and contain no gaps. Use only the CICTT short codes for occurrences and phases;
do not include the full occurrence or phase names.
\end{Verbatim}

\subsection{Ablations.}

For the gold-narrative evaluation, the model receives a shortened version of the main prompt that removes references to agent capabilities while retaining the domain-relevant and task-specific information. The input also includes the analysis narrative, factual narrative, and the probable cause from the official NTSB final report, which investigators create and publish after completing an investigation. These narratives include investigator interpretations, identified causal and contributing factors, and the key factual information deemed relevant for the public-facing report. This setting therefore provides a clean textual input that summarizes the raw evidence files. The taxonomy usage instructions for both occurrence codes and phase-of-flight codes are also included in the model input. This is a zero-shot check: the model outputs the sequence of events in the same format as the main task, and we evaluate it using the same metrics.

\section{Experimental settings}
\label{app:experimental-details}

All experiments use inference only; no training or optimizer is involved.

\paragraph{Test set.}
We use a sample of 134 NTSB dockets, for all six model--harness combinations, giving 804 evaluated runs. We retry API timeouts and errors in our own infrastructure, since this is not a deployment-level evaluation.
\paragraph{Models.}
GPT-5.6-Sol uses \texttt{reasoning\_effort=high}, with temperature left unset. Gemma-4-31B uses temperature 0.
\paragraph{Harnesses.}
We evaluate OpenHands, Codex with web search disabled, and Mini-SWE-Agent. All configurations use a 300-second LLM timeout.
\paragraph{Runtime.}
Trials run through Harbor using Singularity, with 2 CPUs, 4 GB of memory, and a 2,400-second budget per trial.
\paragraph{Trajectory judge.}
GPT-5.6-Sol labels every action using a three-action context window and forced JSON output. We count a bad call, a crash, or a missing tool as an error.

\section{Compute resources}
\label{app:compute-resources}
\paragraph{Hardware.}
We run four trials at a time on an internal cluster using Singularity. Each trial has 2 CPUs and 4 GB of RAM. Models are accessed through a hosted API, so no local GPUs are used.
\paragraph{Runtime.}
A trial usually takes 3--6 minutes and has a 40-minute limit.
\paragraph{Judge calls.}
We use one GPT-5.6-Sol API call to label each action, for about 22,000 short calls in total.

\section{Agent case studies}
\label{app:case-walkthroughs}

These walkthroughs illustrate the harness-level allocation differences in
Section~7: OpenHands spends actions on orchestration and
vision, Codex on content inspection, and Mini-SWE-Agent on extraction.
We hold the backbone fixed (GPT-5.6-Sol) and compare the three harnesses on
the same docket. Case~A is a shared failure: allocation changes, tuple
micro-F1 does not. Case~B is a shared success cluster: the leanest harness
recovers the most gold events.

\begin{table}[htbp]
  \caption{Gold and predicted event sequences for Case A (GPT-5.6-Sol).}
  \label{tab:case-a-sequences}
  \centering
  \setlength{\tabcolsep}{3pt}
  \begin{tabularx}{\linewidth}{@{}>{\raggedright\arraybackslash}p{0.28\linewidth}>{\raggedright\arraybackslash}X@{}}
    \toprule
    \textbf{Sequence} & \textbf{Event tuples} \\
    \midrule
    Gold (ac.\ 1 / ac.\ 2) & \texttt{(CTOL, LDG)} / \texttt{(CTOL, TOF)} \\
    OpenHands & \texttt{(RI, LDG)}, \texttt{(LOC-G, PIM)}, \texttt{(RE, LDG)}, \texttt{(OTHR, PIM)} / \texttt{(RI, TOF)}, \texttt{(LOC-G, PIM)}, \texttt{(RE, TOF)}, \texttt{(OTHR, PIM)} \\
    Codex & \texttt{(AMAN, APR)}, \texttt{(RI, LDG)}, \texttt{(ARC, LDG)} / \texttt{(RI, TOF)}, \texttt{(ARC, TOF)} \\
    Mini-SWE-Agent & \texttt{(RI, APR)}, \texttt{(LOC-I, PIM)} / \texttt{(RI, TOF)}, \texttt{(LOC-G, PIM)} \\
    \bottomrule
  \end{tabularx}
\end{table}

\begin{table}[htbp]
  \caption{Harness-level process contrast for Case A (GPT-5.6-Sol).}
  \label{tab:case-a-process-contrast}
  \centering
  \setlength{\tabcolsep}{3pt}
  \begin{tabularx}{\linewidth}{@{}>{\raggedright\arraybackslash}p{0.22\linewidth}>{\raggedright\arraybackslash}X>{\raggedright\arraybackslash}X>{\raggedright\arraybackslash}X@{}}
    \toprule
    \textbf{Dimension} & \textbf{OpenHands} & \textbf{Codex} & \textbf{Mini-SWE} \\
    \midrule
    Dominant actions & Orchestrate 11, inspect 12 & Inspect 22, orchestrate 0 & Extract 31, inspect 4 \\
    Evidence path & Render scanned 6120s; view pages & Render pages; \texttt{ffmpeg} video frames & \texttt{ffmpeg} plus repeated extract/OCR attempts \\
    Image-targeting actions & 14 & 22 & 3 \\
    Taxonomy lookups & 3 & 4 & 7 \\
    Tokens inspected (text) & 0 & 190 & 5{,}077 \\
    Total tool calls & 39 & 40 & 59 \\
    Wall time & 286\,s & 256\,s & 807\,s \\
    Tuple / occ.\ F1 & 0.00 / 0.00 & 0.00 / 0.00 & 0.00 / 0.00 \\
    Key failure mode & \texttt{CTOL}$\rightarrow$\texttt{RI}/\texttt{RE} after excluding \texttt{MAC}/\texttt{GCOL} & Same \texttt{RI} family plus \texttt{AMAN}/\texttt{ARC} & Same \texttt{RI} family; \texttt{LOC-I} after video extract \\
    \bottomrule
  \end{tabularx}
\end{table}

\subsection{Case A: Two-aircraft runway collision}
\label{app:case-a}

\noindent\textbf{Aircraft and setting.} Case ID \texttt{ERA22LA379}; two vintage
biplanes at a private airshow field in Bealeton, Virginia; 20 August 2022.
The docket contains 6 files (PDFs plus one MOV). Both aircraft were
substantially damaged; the two pilots had minor injuries. The gold annotation
is one \texttt{CTOL} event per aircraft.

\paragraph{NTSB narrative.}
The aircraft were operating at a private airport that provided airshows and
airplane rides. Local procedures required landing airplanes to make a low
approach to signal that a landing was imminent, because some aircraft on the
field were not radio-equipped. Landing aircraft had the right-of-way over
aircraft taking off. The landing pilot reported completing the low approach and
then turning final. The departing pilot taxied onto the runway and did not see
the low approach or the subsequent pattern. The landing airplane came down on
the departing airplane before the latter became airborne. Both airplanes had
radios; neither pilot made radio calls.

\paragraph{NTSB probable cause.}
The departing pilot's failure to see and avoid the landing airplane before
takeoff. Contributing was the airport's failure to encourage radio use for
traffic deconfliction when aircraft were so equipped.

\subsubsection{OpenHands}

OpenHands used 39 actions (11 orchestrate, 12 inspect, 6 extract). Because the
pilot 6120 PDFs were scanned, it rendered pages and viewed them. A structured
reasoning step excluded \texttt{MAC} (both aircraft were not airborne) and
\texttt{GCOL} (contact occurred on the runway used for landing and takeoff),
then treated the conflict as \texttt{RI} for both aircraft and added
\texttt{LOC-G}, \texttt{RE}, and \texttt{OTHR} for the post-impact veer and
parked-vehicle contact.

\subsubsection{Codex}

Codex used 40 actions but a different mix: 22 inspect, 0 orchestrate, and 22
image-targeting calls. It rendered the scanned forms and additionally ran
\texttt{ffmpeg} to sample frames from the MOV. It never wrote an explicit
think step. The submitted sequence stays in the same runway-conflict family
(\texttt{RI}) and adds \texttt{AMAN} and \texttt{ARC}. Tuple F1 remains 0.

\subsubsection{Mini-SWE-Agent}

Mini-SWE-Agent used 59 actions and inspected 5{,}077 text tokens, compared
with 0 for OpenHands and 190 for Codex, with 31 extract actions and only 3
image-targeting calls. All 12 OpenHands inspect actions and 21 of the 22
Codex inspect actions were image views, which do not count toward text-token
inspection; the zero is not missing data. The trace is dominated by \texttt{ffmpeg} scene cuts, tool-availability checks,
and OCR/extract retries rather than page viewing. After more taxonomy
lookups (7) than the other two harnesses, it still submits \texttt{RI} for
both aircraft. Wall time is 807\,s versus 256\,s for Codex.

\paragraph{Post hoc analysis.}
The three traces instantiate the corpus-level allocation pattern: OpenHands
plans and views, Codex inspects, Mini-SWE-Agent extracts. None emits
\texttt{CTOL}. The shared error is a taxonomy-boundary decision---treating a
landing/takeoff collision as a runway-incursion sequence---not a failure to
reach the video or the narrative. Extra vision (Codex) and extra extraction
(Mini-SWE-Agent) change the companion codes but not the tuple score.

On the same docket, Gemma-4-31B never targets an image under any harness and
submits \texttt{CTOL} plus \texttt{GCOL} in all three cells (tuple F1 0.50).
That contrast is consistent with the main-text observation that Sol uses
vision when the interface is available, without a corresponding F1 gain.

\begin{table}[htbp]
  \caption{Gold and predicted event sequences for Case B (GPT-5.6-Sol).}
  \label{tab:case-b-sequences}
  \centering
  \setlength{\tabcolsep}{3pt}
  \begin{tabularx}{\linewidth}{@{}>{\raggedright\arraybackslash}p{0.28\linewidth}>{\raggedright\arraybackslash}X@{}}
    \toprule
    \textbf{Sequence} & \textbf{Event tuples} \\
    \midrule
    Gold & \texttt{(WSTRW, LDG)}, \texttt{(ARC, LDG)}, \texttt{(LOC-G, LDG)}, \texttt{(RE, LDG)}, \texttt{(ARC, LDG)} \\
    OpenHands & \texttt{(LOC-G, LDG)}, \texttt{(RE, LDG)}, \texttt{(ARC, LDG)} \\
    Codex & \texttt{(ARC, LDG)}, \texttt{(LOC-G, LDG)}, \texttt{(RE, LDG)}, \texttt{(ARC, LDG)} \\
    Mini-SWE-Agent & \texttt{(OTHR, LDG)}, \texttt{(ARC, LDG)}, \texttt{(LOC-G, LDG)}, \texttt{(RE, LDG)}, \texttt{(ARC, LDG)} \\
    \bottomrule
  \end{tabularx}
\end{table}

\begin{table}[htbp]
  \caption{Harness-level process contrast for Case B (GPT-5.6-Sol).}
  \label{tab:case-b-process-contrast}
  \centering
  \setlength{\tabcolsep}{3pt}
  \begin{tabularx}{\linewidth}{@{}>{\raggedright\arraybackslash}p{0.22\linewidth}>{\raggedright\arraybackslash}X>{\raggedright\arraybackslash}X>{\raggedright\arraybackslash}X@{}}
    \toprule
    \textbf{Dimension} & \textbf{OpenHands} & \textbf{Codex} & \textbf{Mini-SWE} \\
    \midrule
    Dominant actions & Inspect 18, orchestrate 13 & Discover 8, inspect 2 & Extract 15, orchestrate 14 \\
    Evidence path & High-resolution page renders of all 3 PDFs & Two low-resolution preview renders & \texttt{pdftoppm} plus \texttt{apt-get} Tesseract OCR loops \\
    Image-targeting actions & 24 & 2 & 8 \\
    Taxonomy lookups & 8 & 3 & 3 \\
    Tokens inspected (text) & 0 & 0 & 3{,}644 \\
    Total tool calls & 57 & 18 & 43 \\
    Wall time & 480\,s & 119\,s & 544\,s \\
    Tuple F1 & 0.75 & 0.89 & 0.80 \\
    Recovered gold events & \texttt{ARC}, \texttt{LOC-G}, \texttt{RE} & \texttt{ARC} $\times$2, \texttt{LOC-G}, \texttt{RE} & \texttt{ARC} $\times$2, \texttt{LOC-G}, \texttt{RE} \\
    Shared miss & \texttt{WSTRW} & \texttt{WSTRW} & \texttt{WSTRW} \\
    \bottomrule
  \end{tabularx}
\end{table}

\subsection{Case B: Crosswind bounced landing and ground loop}
\label{app:case-b}

\noindent\textbf{Aircraft and setting.} Case ID \texttt{GAA17CA486};
tailwheel-equipped airplane; Nashville, Tennessee; 13 August 2017. The docket
contains 3 PDF files. The airplane sustained substantial damage to the right
wing; there were no injuries. The gold sequence contains 5 coded events.

\paragraph{NTSB narrative.}
The pilot reported that, during landing in crosswind conditions, he initiated
the flare high. The airplane bounced and veered left. As it slowed, it ground
looped to the left, the right main landing gear collapsed, and the right wing
struck the ground. The pilot reported no preaccident mechanical malfunctions.
About ten minutes before the accident the automated weather observation
reported wind from $340^{\circ}$ at 7 knots; the airplane was landing on
runway 2. The pilot did not submit NTSB Form 6120.1.

\paragraph{NTSB probable cause.}
The pilot's improper landing flare in crosswind conditions, which resulted in
a bounced landing, and his subsequent failure to maintain directional control
during the landing roll.

\subsubsection{OpenHands}

OpenHands used 57 actions over 480\,s, including 13 orchestrate calls and 24
image-targeting actions. It rendered the three PDFs at high resolution,
viewed the handwritten pilot statement and damage photo, and verified
\texttt{ARC}, \texttt{LOC-G}, and \texttt{RE}. A think step treated the veer
as \texttt{LOC-G}, the runway departure as \texttt{RE}, and the wing-ground
contact as \texttt{ARC}. It omitted the second \texttt{ARC} (gear collapse)
and the gold \texttt{WSTRW} crosswind code.

\subsubsection{Codex}

Codex finished in 18 actions and 119\,s, with 0 orchestrate calls and only 2
image-targeting actions. It wrote a single low-resolution preview of each
PDF, read the \texttt{ARC}, \texttt{RE}, and \texttt{LOC-G} definitions, and
submitted the four-event landing-control sequence. That is the highest tuple
F1 of the three cells (0.89). It also misses \texttt{WSTRW}.

\subsubsection{Mini-SWE-Agent}

Mini-SWE-Agent used 43 actions and inspected 3{,}644 text tokens, compared
with 0 for both OpenHands and Codex. All 18 OpenHands inspect actions and
both Codex inspect actions were image views, so these zeros reflect page
inspection rather than missing data. After
rendering pages it spent a long extract stretch installing Tesseract and
running repeated OCR passes on the handwritten statement. The extra
preprocessing does not change the recovered control codes
(\texttt{ARC}/\texttt{LOC-G}/\texttt{RE}); it adds an unsupported
\texttt{OTHR} and still misses \texttt{WSTRW}. Tuple F1 is 0.80.

\paragraph{Post hoc analysis.}
All three harnesses recover the bounced-landing / loss-of-control / excursion
cluster from a three-file docket, and all three miss the gold
\texttt{WSTRW} weather code for a 7-knot crosswind. The process, however,
matches Figure~3: OpenHands invests in orchestration and page viewing, Codex
inspects a short render and stops, and Mini-SWE-Agent converts the same
handwritten PDF into an OCR pipeline. Mini-SWE-Agent inspects 3{,}644 text
tokens, compared with 0 for OpenHands and Codex, yet Codex records the
best tuple F1. The remaining error is a code-selection miss that additional
extraction and vision do not repair.

\section{Acknowledgment of AI assistance}

We used AI and LLM-based tools for limited language editing, low-novelty drafting support, literature-search assistance, and help writing or debugging code and LaTeX. The authors verified all content, citations, experiments, and claims, and are responsible for the final paper. AI tools were not listed as authors and were not used as sources of independent research contributions.

\clearpage

\end{document}